\documentclass[10pt,twocolumn]{article}

\usepackage[margin=0.8in]{geometry}

\usepackage{hyperref}
\usepackage{booktabs}
\usepackage{amsfonts}
\usepackage{amsmath}
\usepackage{natbib}
\usepackage{lineno}

\usepackage[table]{xcolor}
\usepackage[T1]{fontenc}
\usepackage{multirow}
\usepackage{graphicx}

\newcommand{\bxi}{\boldsymbol{\xi}}

\newcommand{\bsa}{\boldsymbol{a}}
\newcommand{\bsb}{\boldsymbol{b}}

\newcommand{\bsx}{\boldsymbol{x}}

\newcommand{\bsw}{\boldsymbol{w}}

\newtheorem{theorem}{Theorem}

\newtheorem{proof}{Proof}

\usepackage{titlesec}
\titlespacing\section{0pt}{12pt plus 3pt minus 3pt}{1pt plus 1pt minus 1pt}
\titlespacing\subsection{0pt}{10pt plus 3pt minus 3pt}{1pt plus 1pt minus 1pt}
\titlespacing\subsubsection{0pt}{8pt plus 3pt minus 3pt}{1pt plus 1pt minus 1pt}

\title{Infinite Fourier Features: A Harmonic Generalization of Fourier Feature Networks}

\author{
Juan Molina$^{1}$ \quad
Francisco Sahli~Costabal$^{1,2,3}$\\
\\
$^{1}$National Center for Artificial Intelligence, Santiago, Chile\\
$^{2}$Department of Mechanical and Metallurgical Engineering and Institute for Biological and\\
Medical Engineering, Pontificia Universidad Cat\'olica de Chile, Santiago, Chile\\
$^{3}$Millennium Institute for Intelligent Healthcare Engineering, iHEALTH, Santiago, Chile\\
\texttt{jjmolina1@uc.cl}
}

\begin{document}
\maketitle

\begin{abstract}
Fourier Feature (FF) networks alleviate the frequency bias of coordinate-based neural representations by applying a single set of sine and cosine functions to a frozen random projection. We introduce Infinite Fourier Features ($\infty$FF), a generalization in which these sine and cosine functions are replaced by periodic activations defined through structured infinite Fourier series. In the neural tangent kernel regime, we show that the resulting training dynamics couple the residual spectrum at rationally related frequencies, changing the frequency bias. The coefficient sequence controls both the harmonic content of the activation and the strength of these spectral interactions. We investigate Poisson, heat, and Bessel coefficient profiles across image fitting, denoising, super-resolution, and signed-distance-function representation. Empirically, the proposed $\infty$FF variants consistently improve upon conventional FF networks and achieve competitive or superior performance compared with well-established INR architectures. We further use Poisson $\infty$FF as a drop-in replacement in modified Fourier-feature networks for physics-informed learning and 3D cardiac MRI reconstruction, while retaining the original task-specific losses and all remaining architectural components. These experiments show that the benefits of the proposed harmonic representation extend beyond standard coordinate-fitting problems to more complex architectures and training objectives.
\end{abstract}

\vspace{0.3cm}

\section{Introduction}\label{sec:introduction}

Implicit neural representations (INRs) provide a continuous alternative to discrete signal representations by parameterizing a signal as a neural function of its coordinates \citep{molaei2023implicit, essakine2024we}. Given a coordinate $\mathbf{x}\in\mathbb{R}^{d}$, an INR learns a mapping
\begin{equation}
    f_{\boldsymbol{\theta}}:\mathbb{R}^{d}\rightarrow\mathbb{R}^{q},
    \qquad
    \mathbf{x}\mapsto f_{\boldsymbol{\theta}}(\mathbf{x}),
\end{equation}
where $\boldsymbol{\theta}$ denotes the parameters of a neural network. Depending on the application, the output may represent an image intensity, an audio amplitude, a signed distance value, or another continuous signal quantity. This coordinate-based formulation provides a compact and differentiable representation that can be evaluated at arbitrary spatial resolutions, making INRs attractive for problems such as denoising \citep{kim2022zero}, super-resolution \citep{Cao_2023_CVPR,chen2021learning}, three-dimensional shape modeling \citep{chen2026tripnet,chen2025explorable}, inverse problems \citep{najaf2024towards,zhao2025adaptive} and medical images \citep{sahli2020physics,catalan2025unsupervised}.

Despite their expressive power, standard multilayer perceptrons exhibit a well-known \emph{frequency bias} (FB), also referred to as spectral bias: during optimization, low-frequency components of a target function are typically learned faster than high-frequency components. Early theoretical studies characterized this phenomenon for shallow neural networks with hyperbolic tangent activations \citep{xu2018understanding}. Subsequent works investigated FB from complementary perspectives, including spectral and eigenvalue analyses of the training dynamics \citep{ronen2019convergence,cao2021towards}, qualitative characterizations of the frequency content attainable by neural networks \citep{ramasinghe2022frequency}, and analyses of frequency-dependent convergence in infinite-width regimes \citep{molina2026optimizing,luo2022upper,zhang2021linear}. Although much of this literature initially focused on fully connected architectures, related spectral effects have also been identified in convolutional networks \citep{geifman2022spectral} and Transformers \citep{vasudeva2024simplicity}.

The implications of frequency bias extend beyond signal fitting. Frequency-domain analyses have been used to better understand and improve physics-informed neural networks \citep{wang2021eigenvector,LIU2025106886,XU2025113905}, characterize aspects of neural-network generalization and overfitting \citep{zhang2021linear,xu2021deep}, and design optimization strategies that modify the rate at which different frequencies are learned \citep{geifman2023controlling}. More broadly, FB can be viewed as a particular manifestation of the \emph{simplicity bias} of neural networks, according to which simpler patterns tend to be preferred or learned before more complex ones \citep{arpit2017closer,geirhos2018imagenet,wu2020direction,shah2020pitfalls,kou2023implicit,morwani2024simplicity,yang2024identifying}.

The frequency bias of conventional MLPs is particularly restrictive for INRs because the signals they represent often contain substantial high-frequency information. A prominent strategy for addressing this limitation is therefore to explicitly introduce oscillatory structure into the network. FF mappings encode input coordinates through sinusoidal functions before they are processed by an MLP, whereas sinusoidal representation networks incorporate periodic functions directly as activation functions \citep{sitzmann2020implicit,mildenhall2021nerf}. These approaches substantially improve the ability of coordinate networks to represent fine-scale details and have motivated a growing family of frequency-aware INR architectures.

Recent methods have progressively increased the flexibility of these periodic representations. Among them, SIREN, Gauss, and WIRE networks employ sinusoidal, Gaussian, and wavelet-based activations, respectively \citep{sitzmann2020implicit,ramasinghe2022beyond,saragadam2023wire}. FINER introduces a more flexible variable-periodic activation that extends conventional sinusoidal representations \citep{liu2024finer}. STAF replaces a single sinusoid with a trainable Fourier-like activation whose amplitudes, frequencies, and phases adapt during optimization \citep{morsali2025unified}. FIRE similarly constructs Fourier series representations using multiple sinusoidal components with different frequency scales, amplitude modulation, and learnable phase parameters \citep{PANG2026114413}. CAFE instead extends FF encodings through parallel linear transformations whose outputs interact multiplicatively, allowing a richer collection of frequency components to be synthesized and selected according to the target signal \citep{ke2026content}. Other recent architectures have explored recurrent sinusoidal blocks \citep{cho2026recurrent}, task-dependent modulation of sinusoidal activations \citep{kazerouni2024incode}, and localized frequency representations based on Gabor or wavelet constructions \citep{saragadam2023wire,ko2026flair}.

In this work, we explore a different perspective. Instead of explicitly parameterizing a finite number of Fourier components, we construct activation functions from \emph{infinite Fourier series} whose coefficients follow structured sequences. We refer to this framework as \emph{Infinite Fourier Features} ($\infty$FF). Different choices of Fourier coefficients lead to different nonlinearities and, could impose different spectral profiles on the resulting representation. Moreover, in some case, the network can incorporate infinitely many harmonics while evaluating a compact analytical activation function, without computing an infinite expansion.

This perspective offers two complementary advantages. First, it provides an analytically interpretable alternative to constructing increasingly large finite collections of sinusoidal features: infinitely many harmonics can be encoded through a closed-form function governed by only a small number of parameters. Second, the coefficient decay of the underlying Fourier series provides a principled mechanism for controlling the relative contribution of different frequencies. Instead of treating the activation merely as a nonlinear transformation, $\infty$FF associates it with an explicit spectral distribution whose properties can be studied and adapted to the target problem.

We evaluate this formulation across representative INR tasks, including image fitting, image denoising, super-resolution, and signed distance function (SDF) representation. We also test it as a drop-in replacement in modified Fourier-feature architectures for physics-informed learning and cardiac MRI reconstruction, where the loss functions and the remaining architecture are considerably more complex than MSE coordinate regression.

Our main contributions can be summarized as follows:
\begin{itemize}
    \item We introduce \emph{Infinite Fourier Features}, a harmonic generalization of Fourier Feature (FF) networks in which a sinusoidal feature pair is replaced by a structured infinite Fourier series.
    
    \item We derive frequency-domain training dynamics showing rational spectral coupling between residual frequencies. The coefficient sequence explicitly controls the strength of these interactions without independently parameterizing every harmonic.
    
    \item We study Poisson, heat, and Bessel coefficient sequences as representative spectral profiles. The Poisson choice admits an elementary closed form and provides the most favorable accuracy--cost trade-off in our experiments.
    
    \item We experimentally study $\infty$FF on standard INR problems, including image fitting, denoising, super-resolution, and SDF-based shape representation.

    \item We show that this replacement improves the conventional Fourier Features network on all tested INR benchmarks and also improves modified Fourier-feature networks with task-specific physics-informed and MRI reconstruction losses.
\end{itemize}

\section{Related Work}
\label{sec:related_work}

Two main approaches have been used to enrich the frequency content of implicit neural representations: designing activation functions that introduce oscillatory behavior throughout the network, and encoding input coordinates with frequency-aware features before they enter the network. We review both directions below, with particular attention to FF encodings, which $\infty$FF generalizes.

\paragraph{Activation functions.}
Frequency-aware INRs often replace standard MLP nonlinearities with functions better suited to representing fine-scale signals. SIREN uses sinusoidal activations throughout the network \citep{sitzmann2020implicit}, while Gaussian and Gabor-wavelet activations offer alternative spectral and spatial properties \citep{ramasinghe2022beyond,saragadam2023wire}. More flexible periodic designs include FINER's variable-periodic activation \citep{liu2024finer}, the trainable sinusoidal combinations of STAF and FIRE \citep{morsali2025unified,PANG2026114413}, and the task-conditioned activations of INCODE \citep{kazerouni2024incode}. These methods modify nonlinearities within the network. Our focus is instead the sine--cosine pair used in the \emph{Fourier feature embedding}.

\paragraph{Input encodings.}
FFs map coordinates to sinusoidal features before passing them to an MLP \citep{tancik2020fourier,mildenhall2021nerf}. Subsequent methods enrich this representation by adapting its frequencies or their spatial influence, or by combining periodic features through more elaborate architectures \citep{ke2026content,Feng_2026_CVPR}. $\infty$FF takes a different route: it retains the Fourier-feature architecture but replaces each sine--cosine pair with activations defined by structured infinite Fourier series. Thus, multiple harmonics arise from each projected coordinate without introducing an independently parameterized feature for every harmonic. Unlike a purely representational extension, our analysis also identifies how the coefficient sequence governs coupling between residual frequencies during training.

\section{Method}
\label{sec:infinite_ff}

We consider periodic nonlinearities generated by an infinite Fourier
series. Let $\{c_n\}_{n\geq 1}$ be a real sequence, and define
\begin{align}
    g_{c}(x)   &=  \sum_{n=1}^{\infty}    c_n\cos(2\pi n x), \quad \text{ and } \nonumber \\
    h_{c}(x)    &=    \sum_{n=1}^{\infty}    c_n\sin(2\pi n x).
    \label{eq:general_FF}
\end{align}
We use the same coefficient sequence for both the cosine and sine components.

For the theoretical analysis, we consider the two-layer network
\begin{equation}
\label{eq:infinite_ff_network}
    f_{\theta_t}(\mathbf{x})
    = \frac{1}{\sqrt{2m}}\left(\sum_{k=1}^{m} a_k g_c(\mathbf{w}_k^\top\mathbf{x})
    + b_k h_c(\mathbf{w}_k^\top\mathbf{x})\right),
\end{equation}
where $\mathbf{w}_k\in\mathbb{R}^{d}$ are the frequency parameters and $a_k,b_k$ are the output weights. Here, $\theta_t:=\theta(t)=\{a_1(t),\dots,a_m(t),b_1(t),\dots,b_m(t),\mathbf{w}_1(t),\dots,\mathbf{w}_m(t)\}$, where $t$ denotes continuous training time.

The usual sinusoidal FF network is recovered, in a spectralsense, by  retaining only the first harmonic, $c_1=1$, $c_n=0,$  $n>1.$ $\infty$FF instead distributes spectral mass over infinitely many harmonics, with the decay of $\{c_n\}$ determining their relative importance.

\subsection{Frequency-Domain Training Dynamics}
\label{sec:frequency_dynamics_infinite_ff}

The proposed construction is motivated by the frequency-domain characterization of 2-layer neural-network training developed in \citep{molina2026optimizing}. Under the neural tangent regime, mean squared error loss, and continuous time gradient descent, the evolution of the frequency residual $\widehat r_{\theta_t} := \mathcal{F}[f_{\theta_t}-f]$ is determined by the Fourier spectrum of the activation together with the initialization density $\rho_{\mathbf w}$ of the frequency parameters.

\begin{theorem}[Infinite Fourier Feature dynamics]
\label{thm:infinite_ff_dynamics}
Assume
\begin{equation}\label{eq:coefficient_conditions}
   \sum_{n=1}^{\infty}|c_n|<\infty, \quad \text{ and } \quad \sum_{n=1}^{\infty}n|c_n|<\infty. 
\end{equation}
Under the assumptions of the NTK regime, suppose that $\mathbb{E}[\bsa(0)^2]=\mathbb{E}[\bsb(0)^2]=\sigma_{a}^{2}$ and that $\rho_{\bsw}$ is an even function. Then, the frequency dynamics of the network in \eqref{eq:infinite_ff_network} are given by
\begin{align}
    \frac{\partial\widehat{r}_{\theta_t}}{\partial t}(\boldsymbol{\xi})=
    & \sigma_a^2 \operatorname{div} \left[    \sum_{m,n=1}^{\infty}  \frac{m c_m c_n}{n^{d-1}}    \rho_{\mathbf{w}} \left(     \frac{\boldsymbol{\xi}}{n}  \right) \nabla   \widehat{r}_{\theta_t}  \left( \frac{m}{n}\boldsymbol{\xi}  \right)\right] \nonumber \\
    & -\sum_{m,n=1}^{\infty}\frac{c_m c_n}{n^d}\rho_{\mathbf{w}}\left(    \frac{\boldsymbol{\xi}}{n}\right)\widehat{r}_{\theta_t}\left(  \frac{m}{n}\boldsymbol{\xi}\right).\label{eq:infinite_ff_dynamics}
\end{align}
for $t>0$, with initial condition
\begin{equation}
    \widehat{r}_0(\bxi) = \widehat{r}_{\theta_0}(\bxi) = \mathcal{F}_{\bsx \rightarrow \bxi} \left[ f_{\theta_0}(\bsx)-f(\bsx) \right].
\end{equation}
\end{theorem}

\subsection{Infinite Harmonics Change the Frequency Dynamics}\label{sec:why_infinite}

Equation~\eqref{eq:infinite_ff_dynamics} contains the complete family of interactions indexed by $(m,n)\in\mathbb{N}^{2}$. For every observed frequency $\boldsymbol{\xi}$, the dynamics therefore involve $\widehat{r}\left((m/n)\boldsymbol{\xi}\right)$ and $\rho_{\mathbf{w}}\left(\boldsymbol{\xi}/n\right)$. Thus, the evolution at $\boldsymbol{\xi}$ is coupled to the residual spectrum evaluated at the rationally rescaled frequency $(m/n)\boldsymbol{\xi}$, while simultaneously sampling the initialization density at the scaled location $\boldsymbol{\xi}/n$. We refer to this mechanism as \emph{spectral coupling}. A term with $m=n$ couples $\boldsymbol{\xi}$ to itself; $m<n$ and $m>n$ couple it to lower and higher frequencies, respectively. The interaction strengths are controlled by $c_m c_n$. Hence, $\{c_n\}$ determines not only the harmonic content of the activation but also the relative strength of the frequency couplings appearing in the dynamics.

In the standard FF network, only the interaction $(m,n)=(1,1)$ is present. In contrast, $\infty$FF instead generates an infinite collection of rational frequency couplings, $\frac{m}{n}\boldsymbol{\xi},$ $ m,n\in\mathbb{N},$ while maintaining a finite-dimensional neural parameterization. This is the main mathematical distinction motivating our construction.

\subsection{Spectral Profiles of the Proposed Activations}\label{sec:spectral_profiles}

The sequence $\{c_n\}$ can be chosen arbitrarily subject to the summability conditions in \eqref{eq:coefficient_conditions}. To examine how spectral decay affects the proposed construction, we consider three representative coefficient sequences. They coincide with Fourier coefficients appearing in familiar periodic kernels, which supplies convenient names and analytical interpretations, but our use of them is as activation families.

We consider three representative examples: the Poisson, heat, and Bessel families. The three constructions differ primarily in how rapidly their Fourier coefficients decay:
\begin{align}
    \text{Poisson:}
    \qquad&
    c_n=r^n,
    \\
    \text{Heat:}
    \qquad&
    c_n=e^{-\tau n^2},
    \\
    \text{Bessel:}
    \qquad&
    c_n=(1+n^2)^{-s}.
\end{align}
These sequences induce qualitatively different harmonic profiles. The heat coefficients decay fastest, the Poisson coefficients decay geometrically, and the Bessel coefficients have a polynomial tail.

The parameters $r$, $\tau$, and $s$ therefore play the role of \emph{spectral-shape parameters}. They determine how quickly the harmonic weights decay and, how strongly different rationally related frequencies interact during training.

The Poisson case is special: both series admit elementary closed forms,
\begin{align}
    g_{\mathrm{P}}(x;r) &=\frac{r\cos(2\pi x)-r^2}{1-2r\cos(2\pi x)+r^2},
    \quad \text{ and } \nonumber \\ 
    h_{\mathrm{P}}(x;r) &= \frac{r\sin(2\pi x)}{1-2r\cos(2\pi x)+r^2}.\label{eq:poisson_sin}
\end{align}
The name follows from the classical periodic Poisson kernel,

\begin{equation}
    P_r(x) = \frac{1-r^2}{1-2r\cos(2\pi x)+r^2} = 1+2\sum_{n=1}^{\infty} r^n\cos(2\pi n x),
\end{equation}
so that $g_{\mathrm{P}}(x;r) = \frac{P_r(x)-1}{2}$.

The parameter $r$ directly controls the spectral decay. For small $r$, higher harmonics are strongly attenuated and the activation approaches a single sinusoid. As $r\rightarrow1^{-}$, the decay becomes slower and a wider range of harmonics contributes appreciably. Unlike the heat and Bessel variants used here, Poisson $\infty$FF can be evaluated exactly using elementary operations. We therefore use it as the default proposed activation in experiments involving task-specific architectures. The names ``heat'' and ``Bessel'' likewise reflect their connection to the corresponding periodic kernels. For the Poisson, heat, and Bessel families, we assume $r\in(0,1)$, $\tau>0$, and $s>1$, respectively, so that the summability conditions in \eqref{eq:coefficient_conditions} are satisfied.

\section{Numerical Experiments}
\label{sec:experiments}

We now evaluate whether the richer harmonic structure introduced by $\infty$FF translates into improved performance across a range of implicit neural representation tasks. Our experiments are divided into two groups.

First, we consider standard representation problems in which the proposed activations can be compared directly with widely used coordinate-based neural networks. These experiments include image fitting, image denoising, image super-resolution, and SDF representation. We compare conventional FF, Poisson, heat, and Bessel $\infty$FF variants, and the non-FF baselines SIREN, FINER, STAF, and INCODE \citep{sitzmann2020implicit,liu2024finer,morsali2025unified,kazerouni2024incode}.

Second, we evaluate $\infty$FF inside two substantially more specialized architectures taken from existing repositories: a Fourier-feature-based PINN framework and Fourier-feature-based network for 2D cardiac cine MRI reconstruction \citep{wang2023expert, catalan2025unsupervised}. In these experiments, we keep the original architectures, losses, and training configurations unchanged and replace only the sine and cosine functions in the Fourier embedding by the proposed Poisson $\infty$FF activation. This allows us to test whether the proposed construction remains beneficial when FFs constitute only one component of a substantially more complex model.

\subsection{Experimental Setup}
\label{sec:experimental_setup}

\paragraph{Network architectures.}
For the FF-like models, including standard FF and the proposed $\infty$FF variants, we use networks with layer dimensions $[d,1024,256,256,q]$, where $d$ denotes the input dimension and $q$ the output dimension of the corresponding task. The first layer implements the feature embedding and remains frozen during training. All subsequent hidden layers follow a standard fully connected architecture with ReLU activations. For the non-FF coordinate networks, namely SIREN, FINER, STAF, and INCODE, we use architectures with dimensions $[d,400,400,400,q]$. These configurations yield comparable numbers of trainable parameters. We use a larger embedding dimension for the FF-like networks because these models benefit substantially from a wide feature representation \citep{molina2026optimizing}.

Unless otherwise specified, all models are trained using an initial learning rate $\eta_0=10^{-3}$ with exponential decay $\eta_k=\eta_0\,0.95^{\left\lfloor k/100\right\rfloor}$, where $k$ denotes the optimization iteration. Unless otherwise specified, all models are trained using the full set of available samples at every iteration. Each architecture is governed by one or more frequency-related hyperparameters that strongly influence its spectral bias and training behavior. For the FF-based models, the first-layer frequencies are initialized from a zero-mean Gaussian distribution with standard deviation $\sigma_w$. The default value of $\sigma_w$ is selected through a grid search on a representative image, yielding $\sigma_w=25$ for image fitting and super-resolution and $\sigma_w=5$ for denoising and SDF reconstruction. Similarly, we use $r=0.3$ for SDF reconstruction and $r=0.05$ for the remaining tasks. For Bessel FF and heat FF, the series is truncated at $N=2$, and we use $s=5$ and $\tau=3$, respectively; these values are also selected through a grid search on a representative image (see appendix). For the non-FF architectures, we follow their original initialization strategies \citep{sitzmann2020implicit,liu2024finer,morsali2025unified,kazerouni2024incode}.

The parameter $r$, $\tau$ and $s$ can be trainable. Nevertheless, we empirically find that only \(r\) should be trainable, as it is the only one that substantially improves the metrics. When these parameters are trainable, we enforce their respective constraints through reparameterization using the \textit{sigmoid}, \textit{softplus}, and $0.5+$\textit{softplus} functions.

\subsection{Image Fitting}
\label{sec:image_fitting}

For the fitting task, we use a dataset of 16 natural images introduced in \citet{tancik2020fourier}. Each image is represented as a coordinate-to-intensity mapping, $f_\Theta:\mathbb{R}^2\rightarrow\mathbb{R}^3$, where the input consists of normalized spatial coordinates and the output corresponds to the RGB intensity. All models are trained for $5000$ optimization steps. 

\begin{figure*}[ht]
    \centering
    \includegraphics[width=.95\textwidth]{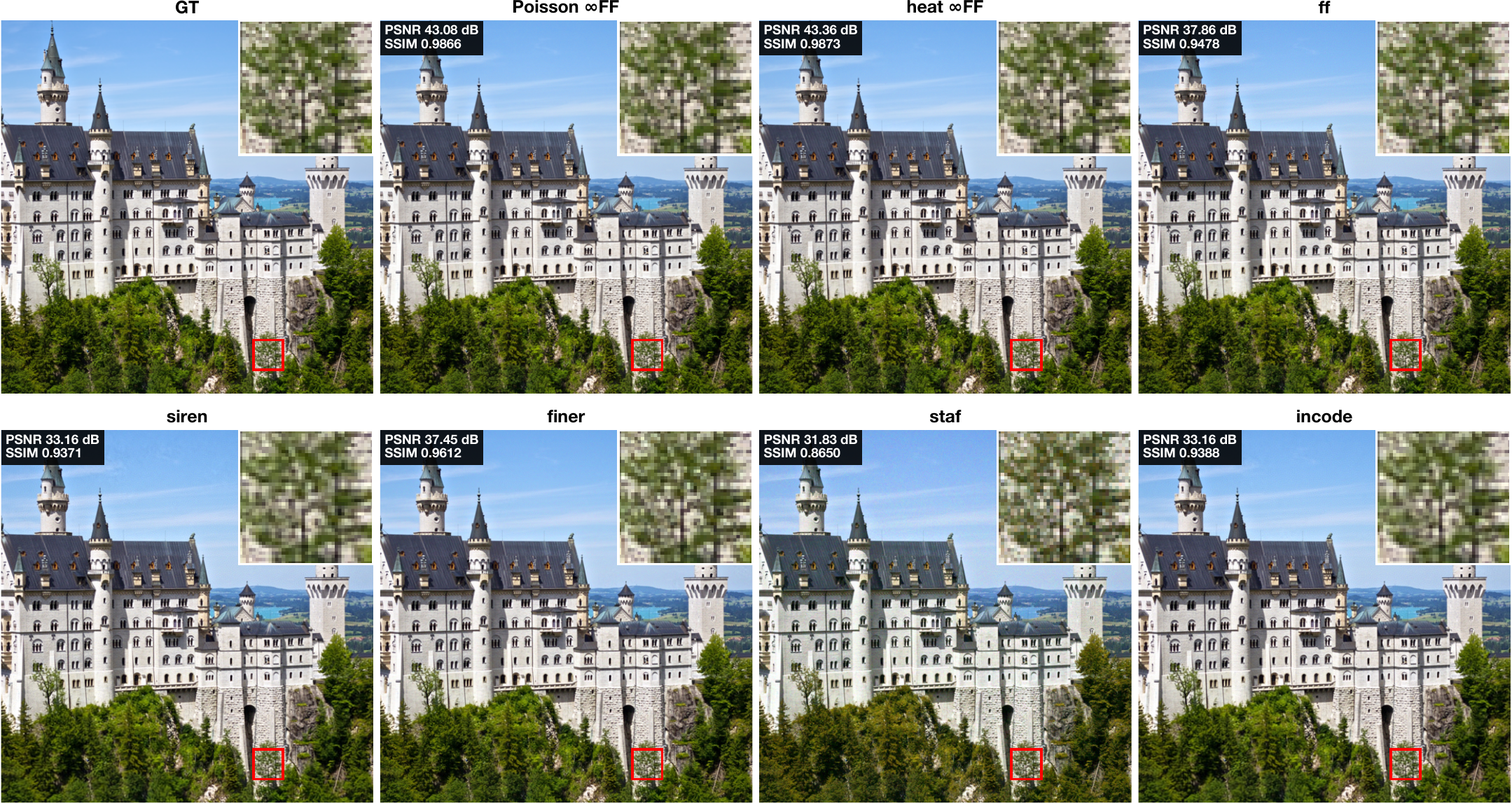}
    \caption{Representative image-fitting results. The first row shows, from left to right, the ground truth, Poisson $\infty$FF, the strongest non-Poisson $\infty$FF variant for this example, and conventional FF. The second row shows the non-FF baselines. }
    \label{fig:image_fitting}
    \vspace{-1mm}
\end{figure*}

For each method, we report reconstruction metrics averaged across the 16 images in Table~\ref{tab:image_fitting}. All three $\infty$FF variants improve upon the conventional FF network and achieve competitive or superior performance compared with the other INR architectures, with Bessel FF obtaining the best overall metrics, followed by heat FF. Representative reconstructions are additionally shown in Figure~\ref{fig:image_fitting} to illustrate qualitative differences in fine structures and high-frequency details. The $\infty$FF variants better preserve fine-grained structures and recover image details more faithfully.

% Fixed configuration: N=2, s=5, t=3.
% besFF: selected N=2, s=5.0, t=3.0
% heatFF: selected N=2, s=5.0, t=3.0
% Requires \usepackage{booktabs} and \usepackage[table]{xcolor}.
\begin{table}[t]
\centering
\caption{Image fitting performance on the 16 natural images from \citet{tancik2020fourier}. The reported values are averaged over the complete set of images. Best results are shown in bold. The best-performing non-$\infty$FF is highlighted in red, while the best and second-best proposed methods are highlighted in dark and light blue, respectively.}
%\vspace{-2mm}
\label{tab:image_fitting}
\begin{tabular}{lcc}
\toprule
Method & PSNR (dB) $\uparrow$ & SSIM $\uparrow$ \\
\midrule
siren & $36.42 \pm 3.51$ & $0.9611 \pm 0.0153$ \\
finer & \cellcolor{red!20}$40.69 \pm 2.96$ & \cellcolor{red!20}$0.9800 \pm 0.0090$ \\
staf & $34.17 \pm 1.97$ & $0.9092 \pm 0.0385$ \\
incode & $36.31 \pm 3.44$ & $0.9605 \pm 0.0151$ \\
ff & $39.82 \pm 1.81$ & $0.9670 \pm 0.0128$ \\
\midrule
besFF & \cellcolor{blue!30}$\mathbf{45.01 \pm 2.95}$ & \cellcolor{blue!30}$\mathbf{0.9911 \pm 0.0036}$ \\
heatFF & \cellcolor{blue!20}$44.82 \pm 2.78$ & \cellcolor{blue!20}$0.9909 \pm 0.0035$ \\
infFF & $44.77 \pm 2.82$ & $0.9907 \pm 0.0036$ \\
\bottomrule
\end{tabular}
%\vspace{-4mm}
\end{table}

\subsection{Image Super-Resolution}
\label{sec:superresolution}

We next evaluate the models in an image $\times2$ super-resolution setting. The network is trained from observations available on a lower-resolution spatial grid and subsequently evaluated on a finer coordinate grid. We use the first 16 images from the DIV2K dataset \citep{agustsson2017ntire}. To reduce computational cost while retaining sufficient spatial detail, the selected images are first downsampled to half their original resolution. The corresponding low-resolution observations are then used to train the implicit representation. All methods are optimized for $5000$ iterations.

\begin{figure*}[ht]
    \centering
     \includegraphics[width=\textwidth]{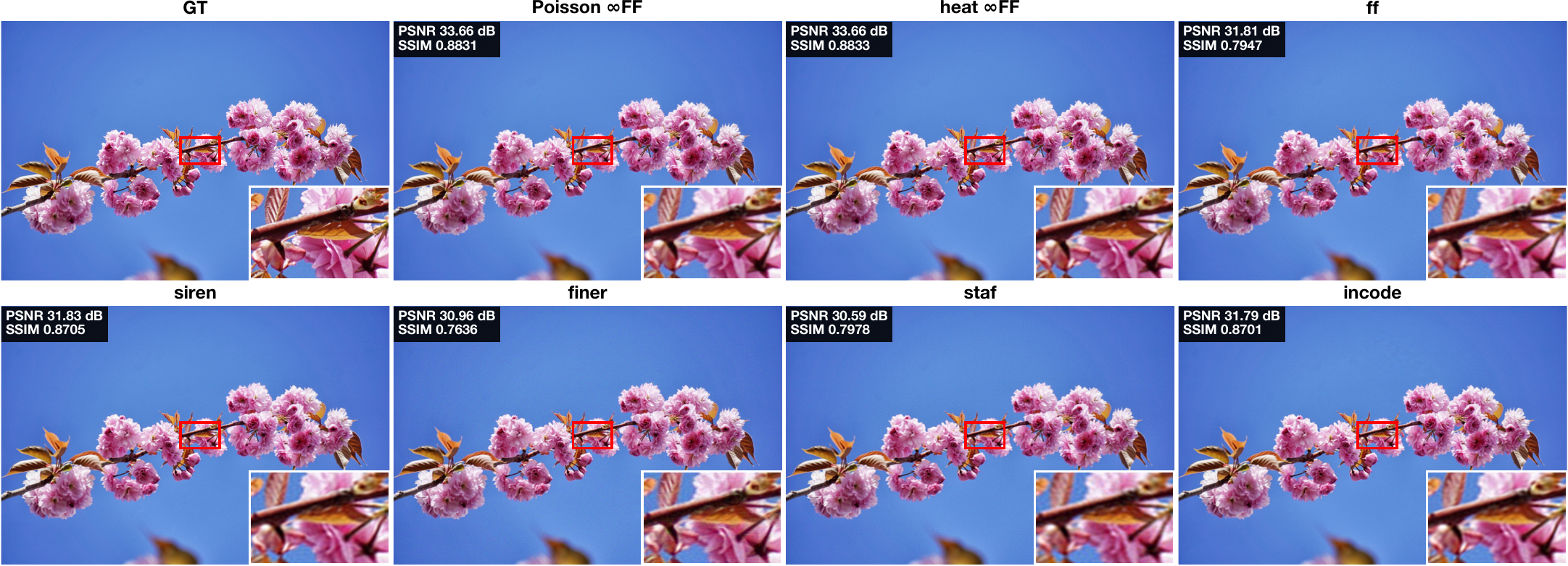}
    \caption{Representative super-resolution results. The first row shows, from left to right, the ground truth, Poisson $\infty$FF, the strongest non-Poisson $\infty$FF variant for this example, and conventional FF. The second row shows the non-FF baselines. }
    \label{fig:superresolution}
    %\vspace{-2mm}
\end{figure*}

Quantitative results are summarized in Table~\ref{tab:superresolution}, while representative reconstructions are shown in Figure~\ref{fig:superresolution}. The $\infty$FF variants again provide the strongest overall performance, with Poisson $\infty$FF obtaining the best metrics, followed by heat $\infty$FF.

% Fixed configuration: N=2, s=5, t=3.
% besFF: selected N=2, s=5.0, t=3.0
% heatFF: selected N=2, s=5.0, t=3.0
% Requires \usepackage{booktabs} and \usepackage[table]{xcolor}.
\begin{table}[t]
\centering
\caption{Super-resolution results on 16 images from DIV2K \citep{agustsson2017ntire}. The values are averaged over the complete set of images. Best results are shown in bold. The best-performing non-$\infty$FF is highlighted in red, while the best and second-best proposed methods are highlighted in dark and light blue, respectively.}
%\vspace{-2mm}
\label{tab:superresolution}
\begin{tabular}{lcc}
\toprule
Method & PSNR (dB) $\uparrow$ & SSIM $\uparrow$ \\
\midrule
siren & $27.55 \pm 4.62$ & $0.7712 \pm 0.1219$ \\
finer & \cellcolor{red!20}$28.08 \pm 4.47$ & \cellcolor{red!20}$0.7920 \pm 0.0987$ \\
staf & $27.03 \pm 4.06$ & $0.7457 \pm 0.0987$ \\
incode & $27.51 \pm 4.60$ & $0.7700 \pm 0.1222$ \\
ff & $27.70 \pm 4.08$ & $0.7481 \pm 0.0822$ \\
\midrule
besFF & $28.68 \pm 4.53$ & $0.8141 \pm 0.0885$ \\
heatFF & \cellcolor{blue!20}$28.70 \pm 4.53$ & \cellcolor{blue!20}$0.8154 \pm 0.0873$ \\
infFF & \cellcolor{blue!30}$\mathbf{28.71 \pm 4.54}$ & \cellcolor{blue!30}$\mathbf{0.8154 \pm 0.0872}$ \\
\bottomrule
\end{tabular}
%\vspace{-4mm}
\end{table}

\subsection{Image Denoising}
\label{sec:denoising}

We also evaluate the models under noisy observations. This setting tests whether the harmonic profiles provide a useful architectural bias when the coordinate network is trained directly from corrupted data. The noise is modeled by adding Poisson-distributed photon noise (mean count = 10), producing highly noisy images.

For this experiment, we use the last 16 images from the DIV2K test dataset \citep{agustsson2017ntire}, downsampled to one-half of their original resolution. We train all models for 2000 iterations to limit overfitting to the noise. Evaluation is performed against the corresponding clean images.

\begin{figure*}[t]
    \centering
     \includegraphics[width=\textwidth]{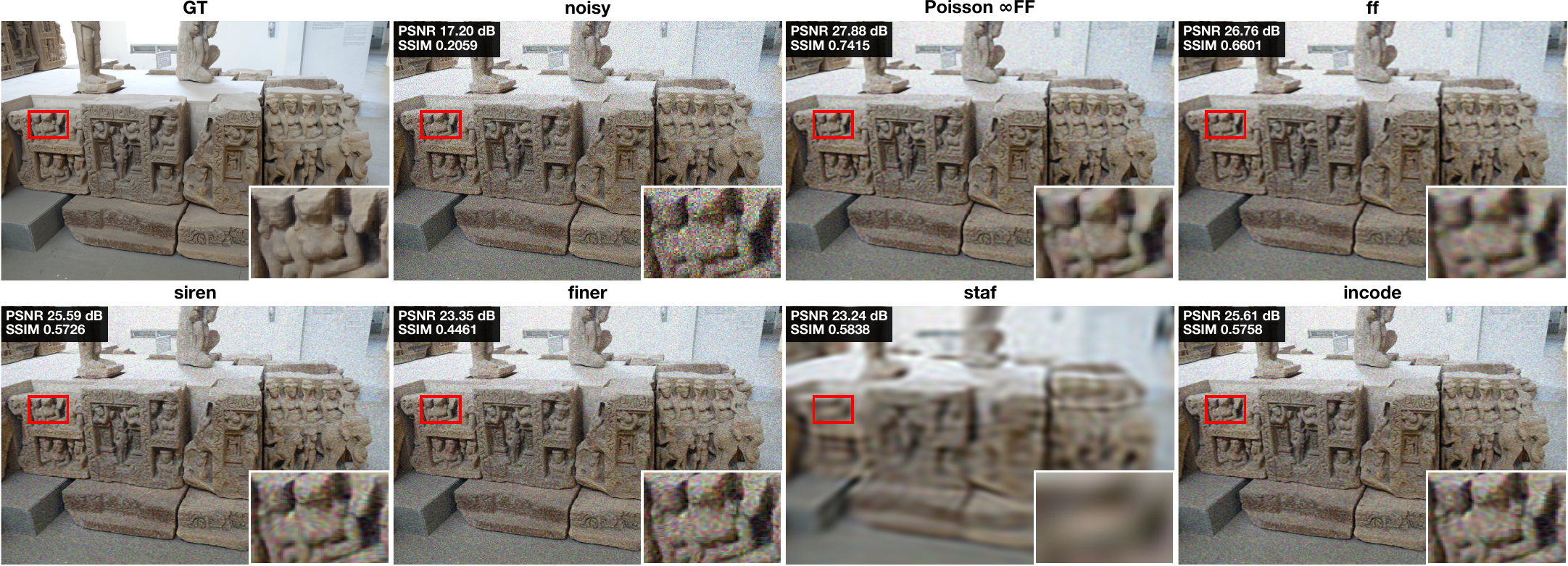}
    \caption{Representative denoising results. The first row shows, from left to right, clean ground truth, the noisy image, Poisson $\infty$FF, and conventional FF; the second row shows the non-FF baselines.}
    \label{fig:denoising}
    %\vspace{-2mm}
\end{figure*}

We report quantitative reconstruction metrics in Table~\ref{tab:denoising} and representative examples in Figure~\ref{fig:denoising}. The $\infty$FF variants again outperform the established INR baselines, with the three proposed variants achieving similar quantitative performance. The magnified regions further show that the proposed models more effectively suppress high-frequency noise artifacts while preserving structures that closely match the clean ground truth.

% Fixed configuration: N=2, s=5, t=3.
% besFF: selected N=2, s=5.0, t=3.0
% heatFF: selected N=2, s=5.0, t=3.0
% Requires \usepackage{booktabs} and \usepackage[table]{xcolor}.
\begin{table}[t]
\centering
\caption{Image-denoising results on 16 images from DIV2K \citep{agustsson2017ntire}. All models are trained for $2000$ iterations to limit fitting of the observation noise. Best results are shown in bold. The best non-$\infty$FF is highlighted in red, while the best and second-best proposed methods are highlighted in dark and light blue, respectively.}
%\vspace{-2mm}
\label{tab:denoising}
\begin{tabular}{lcc}
\toprule
Method & PSNR (dB) $\uparrow$ & SSIM $\uparrow$ \\
\midrule
siren & $25.61 \pm 1.09$ & $0.6272 \pm 0.0568$ \\
finer & $23.74 \pm 0.72$ & $0.5218 \pm 0.0801$ \\
staf & $21.69 \pm 1.84$ & $0.5327 \pm 0.1444$ \\
incode & $25.65 \pm 1.11$ & $0.6306 \pm 0.0559$ \\
ff & \cellcolor{red!20}$26.04 \pm 1.60$ & \cellcolor{red!20}$0.6774 \pm 0.0439$ \\
\midrule
besFF & $26.93 \pm 1.63$ & $0.7261 \pm 0.0448$ \\
heat & \cellcolor{blue!30}$\mathbf{26.94 \pm 1.64}$ & \cellcolor{blue!30}$\mathbf{0.7283 \pm 0.0448}$ \\
infFF & \cellcolor{blue!20}$26.93 \pm 1.62$ & \cellcolor{blue!20}$0.7275 \pm 0.0442$ \\
\bottomrule
\end{tabular}
\vspace{-3mm}
\end{table}

\begin{figure*}[t]
    \centering
    \includegraphics[width=\textwidth]{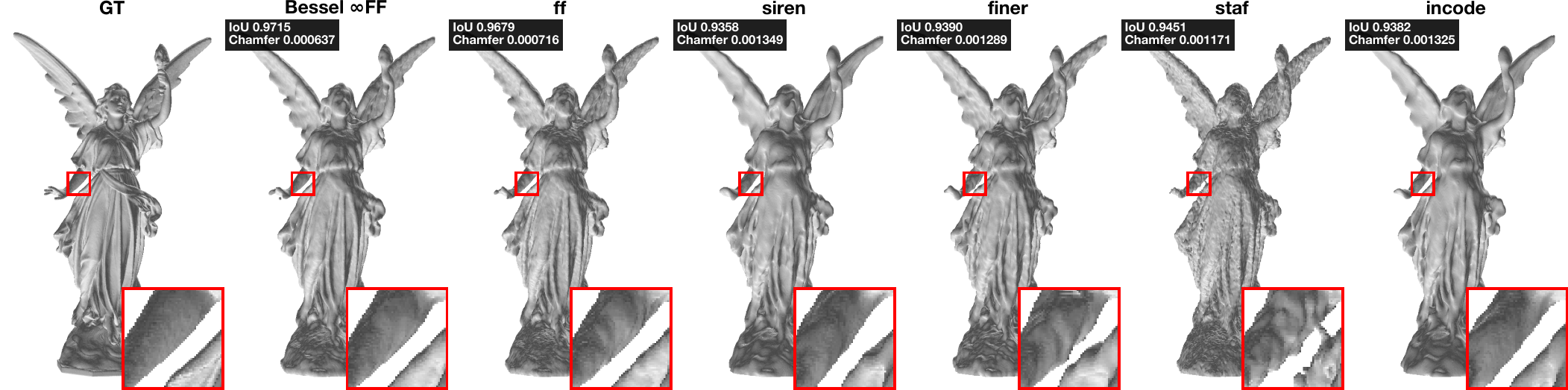}
    \caption{Representative SDF/occupancy reconstruction for Lucy. From left to right: ground truth, Bessel $\infty$FF, conventional FF, and the four non-FF baselines.}
    \label{fig:sdf}
    %\vspace{-4mm}
\end{figure*}

\subsection{Signed Distance Function Representation}
\label{sec:sdf}

To evaluate the proposed representation beyond two-dimensional images, we consider the approximation of three-dimensional signed distance functions. We use four objects from the Stanford 3D Scanning Repository \citep{stanford2014stanford}.

For each object, the network represents a scalar field $f_\Theta:\mathbb{R}^{3}\rightarrow\mathbb{R}$, whose zero level set determines the reconstructed surface. Due to the substantially larger number of spatial samples involved in this experiment, training is performed using mini-batches of $10\,000$ coordinates. All models are trained for $200$ iterations. 

The quantitative results are reported in Table~\ref{tab:sdf_occupancy}. Figure~\ref{fig:sdf} shows representative occupancy reconstructions obtained from the learned signed distance fields. The magnified regions highlight that $\infty$FF more faithfully recovers fine geometric structures, particularly in recessed and shadowed regions of the ground-truth surfaces. In these areas, the baseline reconstructions tend to smooth out or distort the local shape, whereas $\infty$FF better preserves the depth and contour of the underlying geometry.

% Requires \usepackage{booktabs} and \usepackage[table]{xcolor}.
\begin{table}[t]
\centering
\small
\setlength{\tabcolsep}{3.5pt}
\caption{Per-object 3D occupancy reconstruction. IoU is higher-is-better and normalized symmetric surface Chamfer distance is lower-is-better; no averaging is performed across objects. Every object/metric column is ranked independently. Best results are shown in bold. The best-performing non-$\infty$FF is highlighted in red, while the best and second-best proposed methods are highlighted in dark and light blue, respectively.}
%\vspace{-2mm}
\label{tab:sdf_occupancy}
\begin{tabular}{clcccc}
\toprule
Metric & Method & Lucy & Thai & Armadillo & Dragon \\
\midrule
\multirow{8}{*}{\rotatebox[origin=c]{90}{IoU $\uparrow$}} & siren & $0.9358$ & $0.9392$ & $0.9593$ & $0.9574$ \\
 & finer & $0.9390$ & $0.9430$ & $0.9604$ & $0.9613$ \\
 & staf & $0.9451$ & $0.9489$ & $0.9702$ & $0.9686$ \\
 & incode & $0.9382$ & $0.9401$ & $0.9601$ & $0.9593$ \\
 & ff & \cellcolor{red!20}$0.9679$ & \cellcolor{red!20}$0.9678$ & \cellcolor{red!20}$0.9813$ & \cellcolor{red!20}$0.9800$ \\
\cmidrule(lr){2-6}
 & besFF & \cellcolor{blue!30}$\mathbf{0.9715}$ & \cellcolor{blue!30}$\mathbf{0.9699}$ & \cellcolor{blue!30}$\mathbf{0.9828}$ & \cellcolor{blue!30}$\mathbf{0.9826}$ \\
 & heat & \cellcolor{blue!20}$0.9708$ & \cellcolor{blue!20}$0.9692$ & \cellcolor{blue!20}$0.9824$ & \cellcolor{blue!20}$0.9824$ \\
 & infFF & $0.9688$ & $0.9676$ & $0.9814$ & $0.9805$ \\
\midrule
\multirow{8}{*}{\rotatebox[origin=c]{90}{Chamfer $\downarrow$}} & siren & $0.00135$ & $0.00133$ & $0.00120$ & $0.00121$ \\
 & finer & $0.00129$ & $0.00124$ & $0.00116$ & $0.00109$ \\
 & staf & $0.00117$ & $0.00111$ & $0.00090$ & $0.00091$ \\
 & incode & $0.00133$ & $0.00132$ & $0.00118$ & $0.00116$ \\
 & ff & \cellcolor{red!20}$0.00072$ & \cellcolor{red!20}$0.00072$ & \cellcolor{red!20}$0.00060$ & \cellcolor{red!20}$0.00061$ \\
\cmidrule(lr){2-6}
 & besFF & \cellcolor{blue!30}$\mathbf{0.00064}$ & \cellcolor{blue!30}$\mathbf{0.00068}$ & \cellcolor{blue!30}$\mathbf{0.00056}$ & \cellcolor{blue!30}$\mathbf{0.00053}$ \\
 & heat & \cellcolor{blue!20}$0.00065$ & \cellcolor{blue!20}$0.00069$ & \cellcolor{blue!20}$0.00057$ & \cellcolor{blue!20}$0.00054$ \\
 & infFF & $0.00070$ & $0.00073$ & $0.00060$ & $0.00059$ \\
\bottomrule
\end{tabular}
%\vspace{-3mm}
\end{table}

\subsection{$\infty$FF as a Drop-in Replacement }
\label{sec:task_specific}

The previous experiments consider relatively controlled implicit-representation settings to test $\infty $FF network in standard INR tasks. We next investigate a substantially stronger question: whether the proposed activation remains beneficial when inserted into models specifically designed for a particular scientific problem.

For this purpose, we consider two publicly available methods that employ modified FF networks: a physics-informed neural network framework implemented in JAX-PI \citep{wang2023expert} and a Fourier-feature-based model designed specifically for 2D cardiac MRI reconstruction \citep{catalan2025unsupervised}. The corresponding networks contain additional task-dependent architectural components, and their objective functions incorporate substantial prior knowledge about the underlying physical problem.

To isolate the effect of $\infty$FF as much as possible, we retain the original implementations and the state-of-the-art hyperparameter configurations reported by the corresponding works. The only architectural modification is the $\sin(\cdot),\,\cos(\cdot) \longrightarrow h_{\mathrm P}(\cdot;r),\,g_{\mathrm P}(\cdot;r)$. Thus, the random frequencies, subsequent network components, task-specific loss functions, optimization procedures, and other hyperparameters are unchanged. The Poisson parameter $r$ is selected independently for each problem. This experiment therefore evaluates $\infty$FF as a drop-in replacement for conventional sine/cosine Fourier embeddings rather than as a new end-to-end architecture.

\subsubsection{Physics-Informed Neural Networks}\label{sec:jaxpi}

\begin{table}[t]
    \centering
    \caption{PINN results obtained by replacing only the original sine/cosine Fourier embedding of the JAX-PI architecture by Poisson $\infty$FF. All remaining architecture, loss, and training hyperparameters are identical. Best values are shown in bold.}
    \label{tab:jaxpi}
    %\vspace{-2mm}

    \setlength{\tabcolsep}{3pt} % default is 6pt
    \small

    \begin{tabular}{@{}llcc@{}}
        \toprule
        PDE & Method & Train. loss $\downarrow$ & Rel. $L^2$ error $\downarrow$ \\
        \midrule
        Advection
        & Modified FF
        & $1.34\times10^{-4}$
        & $1.53\times10^{-3}$ \\
        
        & $\infty$FF $(r=0.3)$
        & $\mathbf{2.22\times10^{-5}}$
        & $\mathbf{2.22\times10^{-4}}$ \\
        
        \midrule
        Allen--Cahn
        & Modified FF
        & $4.17\times10^{-9}$
        & $2.12\times10^{-5}$ \\
        
        & $\infty$FF $(r=0.8)$
        & $\mathbf{2.27\times10^{-9}}$
        & $\mathbf{9.65\times10^{-6}}$ \\
        
        \midrule
        Stokes
        & Modified FF
        & $\mathbf{2.66\times10^{-6}}$
        & $1.60\times10^{-4}$ \\
        
        & $\infty$FF $(r=0.6)$
        & $9.35\times10^{-6}$
        & $\mathbf{6.52\times10^{-5}}$ \\
        
        \bottomrule
    \end{tabular}
    %\vspace{-3mm}
\end{table}

We first consider the JAX-PI framework for solving partial differential equations with physics-informed neural networks \citep{wang2023expert}. The original architecture employs a modified Fourier-feature representation together with loss functions containing the governing PDE, boundary conditions, initial conditions when applicable, and the additional optimization mechanisms proposed by the corresponding method.

The results are summarized in Table~\ref{tab:jaxpi}. In all three reported PDE benchmarks, the $\infty$FF modification yields a noticeable improvement in the final relative $L^2$ error without modifying the physics-informed loss or the remaining architecture. Moreover, in addition to achieving better final metrics, the $\infty$FF model often reaches a given accuracy substantially earlier than the original FF network (see appendix)

\subsubsection{3D Cardiac MRI Reconstruction}
\label{sec:mri}

\begin{table}[t]
    \centering
    \caption{3D cardiac MRI reconstruction results over eight patients. For each patient, each metric is first averaged over the final $100$ optimization iterations to reduce late-training fluctuations; the table then reports the aggregate statistics across patients. All components of the original method are unchanged except for the spatial FF embedding. }
    %\vspace{-2mm}
    \label{tab:mri}
    \begin{tabular}{lccc}
        \toprule
        Method & PSNR $\uparrow$ & SSIM $\uparrow$ & FSIM $\uparrow$ \\
        \midrule
        Modified FF & 26.42 & 0.8062 &  0.9679  \\
        Poisson $\infty$FF            & $\mathbf{26.65}$ &  $\mathbf{0.8131}$ &  $\mathbf{0.9699}$ \\
        \bottomrule
    \end{tabular}
    %\vspace{-5mm}
\end{table}

Our final experiment considers a substantially different setting: 3D cardiac MRI reconstruction using an architecture specifically designed for this inverse problem \citep{catalan2025unsupervised}. The reference method uses a modified FF network as one component of a larger reconstruction framework. In particular, both the network architecture and the objective function incorporate information specific to the MRI acquisition and reconstruction problem. 

As in the PINN experiment, we use the original state-of-the-art configuration and modify only the spatial Fourier embedding. Specifically, every occurrence of the conventional sine/cosine feature pair is replaced by the corresponding Poisson $\infty$FF pair, while all other architectural components and loss terms remain unchanged.

The experiment is performed on eight patients with approximately $26\times$ acceleration,
using 8 radial spokes per frame out of the 196 spokes available in the
fully sampled acquisition. Because the default configuration exhibits oscillatory late-training dynamics, we report, for each run, the mean metric over the final $100$ optimization iterations and subsequently aggregate the results across the eight patients. The quantitative results are presented in Table~\ref{tab:mri}. Replacing the original Fourier embedding with $\infty$FF consistently improves the reconstruction metrics. These results suggest that the benefits of the proposed harmonic representation can persist in task-specific architectures trained with substantially more complex objectives. See appendix for the qualitative results.

\section{Conclusion}
\label{sec:conclusion}

In this work, we introduced $\infty$FF, a generalization of FF networks that replaces the conventional single-harmonic sine/cosine embedding with a structured harmonic expansion. Our theoretical analysis shows that this modification introduces explicit coupling between rescaled frequencies, providing a frequency-learning mechanism that differs from that of standard FF networks.

Across image fitting, super-resolution, denoising, and 3D SDF reconstruction, $\infty$FF consistently improves upon the standard FF baseline and achieves competitive or superior performance compared with established INR architectures, including SIREN, FINER, STAF, and INCODE. Moreover, when used as a drop-in replacement in more complex PINN and cardiac MRI reconstruction pipelines, $\infty$FF improves the corresponding metrics without modifying the remaining architecture or training objective. Among the considered variants, the Poisson formulation is particularly attractive because its infinite harmonic expansion admits a closed-form expression, avoiding explicit series truncation and reducing the computational cost of automatic differentiation. Overall, these results suggest that structured harmonic enrichment provides a simple and effective extension of FF networks across a broad range of INR applications.

\section*{LLM Usage Statement}

During the preparation of this work, the authors used ChatGPT (OpenAI) and Claude (Anthropic) for language editing, including improving the clarity, grammar, and readability of the manuscript, and for coding assistance during the implementation of the experiments. These tools were used to assist with written text and code; they did not generate or determine the research methodology, mathematical derivations, experimental design, data, results, or scientific conclusions. All AI-assisted content was reviewed, verified, and edited by the authors, who take full responsibility for the final manuscript and its contents.

\bibliographystyle{unsrtnat}
\bibliography{references} 

\clearpage
\appendix

\section{Frequency dynamics of the $\infty$FF}\label{app:DerivationFB}

We derive Theorem~1 from the general frequency-domain dynamics of a two-layer neural network. Under the assumptions of \citep{molina2026optimizing}, for a sufficiently regular activation $g$ one has, in the sense of distributions,
\begin{align}
    & \left\langle\frac{\partial \widehat{r}_{\theta_t}}{\partial t},\psi\right\rangle 
     =  -\frac{\sigma_a^2}{4\pi^2}\int_{\mathbb{R}^{d}}\overline{\nabla\psi(\boldsymbol{\xi})} \\
    & \cdot \int_{\mathbb{R}^2}\nabla\widehat{r}_{\theta_t}\left(\frac{y'}{y}\boldsymbol{\xi}\right) \rho_{\mathbf{w}} \left(\frac{\boldsymbol{\xi}}{y}\right) \frac{\overline{\widehat{g'}(y')}\widehat{g'}(y)}{|y|^{d}}\,dy'\,dy\,d\boldsymbol{\xi} \nonumber\\
    &-\int_{\mathbb{R}^{d}}\overline{\psi(\boldsymbol{\xi})} \int_{\mathbb{R}^2}\widehat{r}_{\theta_t} \left(\frac{y'}{y}\boldsymbol{\xi}\right) \rho_{\mathbf{w}} \left(\frac{\boldsymbol{\xi}}{y}\right) \frac{\overline{\widehat{g}(y')}\widehat{g}(y)}{|y|^{d}} \,dy'\,dy\,d\boldsymbol{\xi}, \nonumber  \label{eq:general_frequency_dynamics}
\end{align}
where $\widehat{r}_{\theta_t}:=\mathcal{F}[f_{\theta_t}-f]$, with $f$ denoting the target function, $\rho_{\mathbf w}$ the initialization density from which the frequencies $\mathbf w$ are sampled, and $\sigma_a$ the standard deviation of the initialization density $\rho_a$ of the output weights. The identity is understood in duality with $\psi\in\mathcal{S}(\mathbb{R}^{d})$, where $\mathcal{S}$ denotes the Schwartz space.

We recall, that the activations
\begin{align}
    g_c(x)&=\sum_{n=1}^{\infty}c_n\cos(2\pi nx),
    &    h_c(x)&=\sum_{n=1}^{\infty}c_n\sin(2\pi nx),
\end{align}

\begin{proof}[Theorem 1]
The Fourier transforms of the two activation functions are
\begin{align}
\widehat g_1(y)
&=
\frac12
\sum_{n=1}^{\infty}
c_n
\left[
\delta(y-n)+\delta(y+n)
\right],
\\
\widehat g_2(y)
&=
\frac{1}{2i}
\sum_{n=1}^{\infty}
c_n
\left[
\delta(y-n)-\delta(y+n)
\right].
\end{align}
We first consider the contributions associated with the trainable first-layer parameters $\mathbf w$. From the general frequency-space dynamics, the contribution corresponding to $g_1'$ is
\begin{align}
    I_1 =& -\frac{\sigma_a^2}{4\pi^2} \int_{\mathbb R^d} \nabla\overline{\psi(\boldsymbol\xi)} \\
    &\cdot \int_{\mathbb R^2}\nabla\widehat r_{\theta_t}\left(\frac{y'}{y}\boldsymbol\xi\right)\rho_{\mathbf w}\left(\frac{\boldsymbol\xi}{y}\right)\frac{\overline{\widehat{g_1'}(y')}\widehat{g_1'}(y)}{|y|^d}\,dy'\,dy\,d\boldsymbol\xi . \nonumber
\end{align}
Substituting the Fourier transform of $g_1'$ gives
\begin{align}
    = &-\frac{\sigma_a^2}{4}\sum_{m,n=1}^{\infty}\frac{mn}{n^d}\,c_m c_n\int_{\mathbb R^d}\nabla\overline{\psi(\boldsymbol\xi)}\\
    & \cdot  \Bigg[\nabla\widehat r_{\theta_t}\left(\frac{m}{n}\boldsymbol\xi\right)\rho_{\mathbf w}\left(\frac{\boldsymbol\xi}{n}\right)
    -\nabla\widehat r_{\theta_t}\left(-\frac{m}{n}\boldsymbol\xi\right)\rho_{\mathbf w}\left(-\frac{\boldsymbol\xi}{n}\right) \nonumber \\
    & -\nabla\widehat r_{\theta_t}\left(-\frac{m}{n}\boldsymbol\xi\right)\rho_{\mathbf w}\left(\frac{\boldsymbol\xi}{n}\right)+\nabla\widehat r_{\theta_t}\left(\frac{m}{n}\boldsymbol\xi\right)\rho_{\mathbf w}\left(-\frac{\boldsymbol\xi}{n}\right)\Bigg]d\boldsymbol\xi. \nonumber
\end{align}
Since $\rho_{\mathbf w}$ is even,
\begin{align}
    I_1 = & -\frac{\sigma_a^2}{2}\sum_{m,n=1}^{\infty}\frac{m}{n^{d-1}}\,c_m c_n\int_{\mathbb R^d}\nabla\overline{\psi(\boldsymbol\xi)} \label{eq:I1-general} \\
    & \cdot\Bigg[\nabla\widehat r_{\theta_t}\left(\frac{m}{n}\boldsymbol\xi\right)  -\nabla\widehat r_{\theta_t}\left(-\frac{m}{n}\boldsymbol\xi\right)\Bigg]\rho_{\mathbf w}\left(\frac{\boldsymbol\xi}{n}\right)d\boldsymbol\xi .\nonumber
\end{align}
Similarly, the $g_2'$ contribution is
\begin{align}
    I_2 = & -\frac{\sigma_a^2}{2}\sum_{m,n=1}^{\infty}\frac{m}{n^{d-1}}\,c_m c_n\int_{\mathbb R^d}\nabla\overline{\psi(\boldsymbol\xi)} \label{eq:I2-general} \\
    & \cdot\Bigg[\nabla\widehat r_{\theta_t}\left(\frac{m}{n}\boldsymbol\xi\right)  + \nabla\widehat r_{\theta_t}\left(-\frac{m}{n}\boldsymbol\xi\right)\Bigg]\rho_{\mathbf w}\left(\frac{\boldsymbol\xi}{n}\right)d\boldsymbol\xi .\nonumber
\end{align}
Therefore, 
\begin{align}
    & I_1+I_2= \label{eq:gradient-general} \\
    &-\sigma_a^2\sum_{m,n=1}^{\infty}\frac{mc_m c_n}{n^{d-1}}\int_{\mathbb R^d}\nabla\overline{\psi(\boldsymbol\xi)}\cdot\nabla\widehat r_{\theta_t}\left(\frac{m}{n}\boldsymbol\xi\right)\rho_{\mathbf w}\left(\frac{\boldsymbol\xi}{n}\right)d\boldsymbol\xi . \nonumber
\end{align}

We now consider the zeroth-order contributions associated with the output parameters $a$ and $b$, obtaining 
\begin{align}
    I_3+I_4=-\sum_{m,n=1}^{\infty}\frac{c_m c_n}{n^d}\int_{\mathbb R^d}\overline{\psi(\boldsymbol\xi)}\widehat r_{\theta_t}\left(\frac{m}{n}\boldsymbol\xi\right)\rho_{\mathbf w}\left(\frac{\boldsymbol\xi}{n}\right)d\boldsymbol\xi .\label{eq:zeroth-general}
\end{align}
where $I_3$ and $I_4$ denote the contributions of $g_1$ and $g_2$, respectively.
Combining \eqref{eq:gradient-general} and \eqref{eq:zeroth-general}, we obtain the weak dynamics
\begin{align}
    &-\left\langle\frac{\partial\widehat u_{\theta_t}}{\partial t},\psi\right\rangle \label{eq:general-Schwartz-dynamics}\\
    = & \sigma_a^2\sum_{m,n=1}^{\infty}\frac{mc_m c_n}{n^{d-1}}\int_{\mathbb R^d}\nabla\overline{\psi(\boldsymbol\xi)}\cdot\nabla\widehat r_{\theta_t}\left(\frac{m}{n}\boldsymbol\xi\right)\rho_{\mathbf w}\left(\frac{\boldsymbol\xi}{n}\right)d\boldsymbol\xi\nonumber\\
    &+\sum_{m,n=1}^{\infty}\frac{c_m c_n}{n^d}\int_{\mathbb R^d}\overline{\psi(\boldsymbol\xi)}\widehat r_{\theta_t}\left(\frac{m}{n}\boldsymbol\xi\right)\rho_{\mathbf w}\left(\frac{\boldsymbol\xi}{n}\right)d\boldsymbol\xi . \nonumber
\end{align}
Integrating the first term by parts gives
\begin{align}
    \frac{\partial\widehat u_{\theta_t}}{\partial t}
    =&\sigma_a^2\operatorname{div}\left[\sum_{m,n=1}^{\infty}\frac{mc_m c_n}{n^{d-1}}\rho_{\mathbf w}\left(\frac{\boldsymbol\xi}{n}\right)\nabla\widehat r_{\theta_t}\left(\frac{m}{n}\boldsymbol\xi\right)\right]\nonumber\\
    &-\sum_{m,n=1}^{\infty}\frac{c_m c_n}{n^d}\rho_{\mathbf w}\left(\frac{\boldsymbol\xi}{n}\right)\widehat r_{\theta_t}\left(\frac{m}{n}\boldsymbol\xi\right),
\end{align}
in the sense of distributions.

Finally, assumptions of Theorem~1 imply
\begin{align}
    &\sum_{m,n=1}^{\infty} mn\,|c_m c_n|
    =\left(\sum_{n=1}^{\infty}n|c_n|\right)^2<\infty, \\
    &\sum_{m,n=1}^{\infty}|c_m c_n|=\left(\sum_{n=1}^{\infty}|c_n|\right)^2<\infty.
\end{align}
Together with the assumptions of the general frequency-dynamics theorem, these bounds justify the corresponding series in the distributional formulation and complete the proof.
\end{proof}

\subsection{Poisson $\infty$FF}

We recall the geometric-series identity
\begin{equation}
    \sum_{n=1}^{\infty}z^n=\frac{z}{1-z},\qquad |z|<1.
\end{equation}
Then, with \(z=re^{i2\pi x}\), we obtain
\begin{align}
    \sum_{n=1}^{\infty}r^n e^{i2\pi n x}
    &= \frac{re^{i2\pi x}}{1-re^{i2\pi x}} \\
    &=\frac{re^{i2\pi x}(1-re^{-i2\pi x})}{|1-re^{i2\pi x}|^2} \nonumber \\
    &=\frac{r\cos(2\pi x)-r^2+i\,r\sin(2\pi x)}{1-2r\cos(2\pi x)+r^2}. \nonumber
\end{align}
Taking real and imaginary parts yields
\begin{align}
    g_1(x;r)=\sum_{n=1}^{\infty}r^n\cos(2\pi n x)
    &= \frac{r\cos(2\pi x)-r^2}{1-2r\cos(2\pi x)+r^2},\\
    g_2(x;r)=\sum_{n=1}^{\infty}r^n\sin(2\pi n x)
    &=\frac{r\sin(2\pi x)}{1-2r\cos(2\pi x)+r^2}.
\end{align}
These expressions are valid for every \(|r|<1\).

\subsection{Frequency learning rate of $\infty$FF}
\label{app:infFF_FLR}

For Infinite FF, neglecting the diffusion contribution proportional to $\sigma_a^2$ in Theorem~1 yields
\begin{equation}
    \frac{\partial\widehat r_{\theta_t}}{\partial t}(\boldsymbol{\xi})
    =-\sum_{m,n=1}^{\infty}\frac{c_m c_n}{n^d}\rho_{\mathbf w} \left(\frac{\boldsymbol\xi}{n}\right) \widehat r_{\theta_t}\left(\frac{m}{n}\boldsymbol\xi\right).
    \label{eq:infFF_frozen_appendix}
\end{equation}
This approximation is appropriate when $\sigma_a\ll 1$, while it holds exactly when the first-layer frequencies are frozen.

The standard FF dynamics are recovered by choosing $c_1=1$ and $c_n=0,\quad n\geq2$. Indeed, only the term $m=n=1$ remains in \eqref{eq:infFF_frozen_appendix}, giving
\begin{equation}
    \frac{\partial \widehat r_{\theta_t}}{\partial t}(\boldsymbol{\xi})
    =-\rho_{\mathbf w}(\boldsymbol{\xi})\widehat r_{\theta_t}(\boldsymbol{\xi}).
\end{equation}
Consequently,
\begin{equation}
    \widehat r_{\theta_t}(\boldsymbol{\xi})
    =
    \widehat r_{\theta_0}(\boldsymbol{\xi})
    e^{-\rho_{\mathbf w}(\boldsymbol{\xi})t}.
\end{equation}

\begin{figure*}[ht]
    \centering
    \includegraphics[width=.95\textwidth]{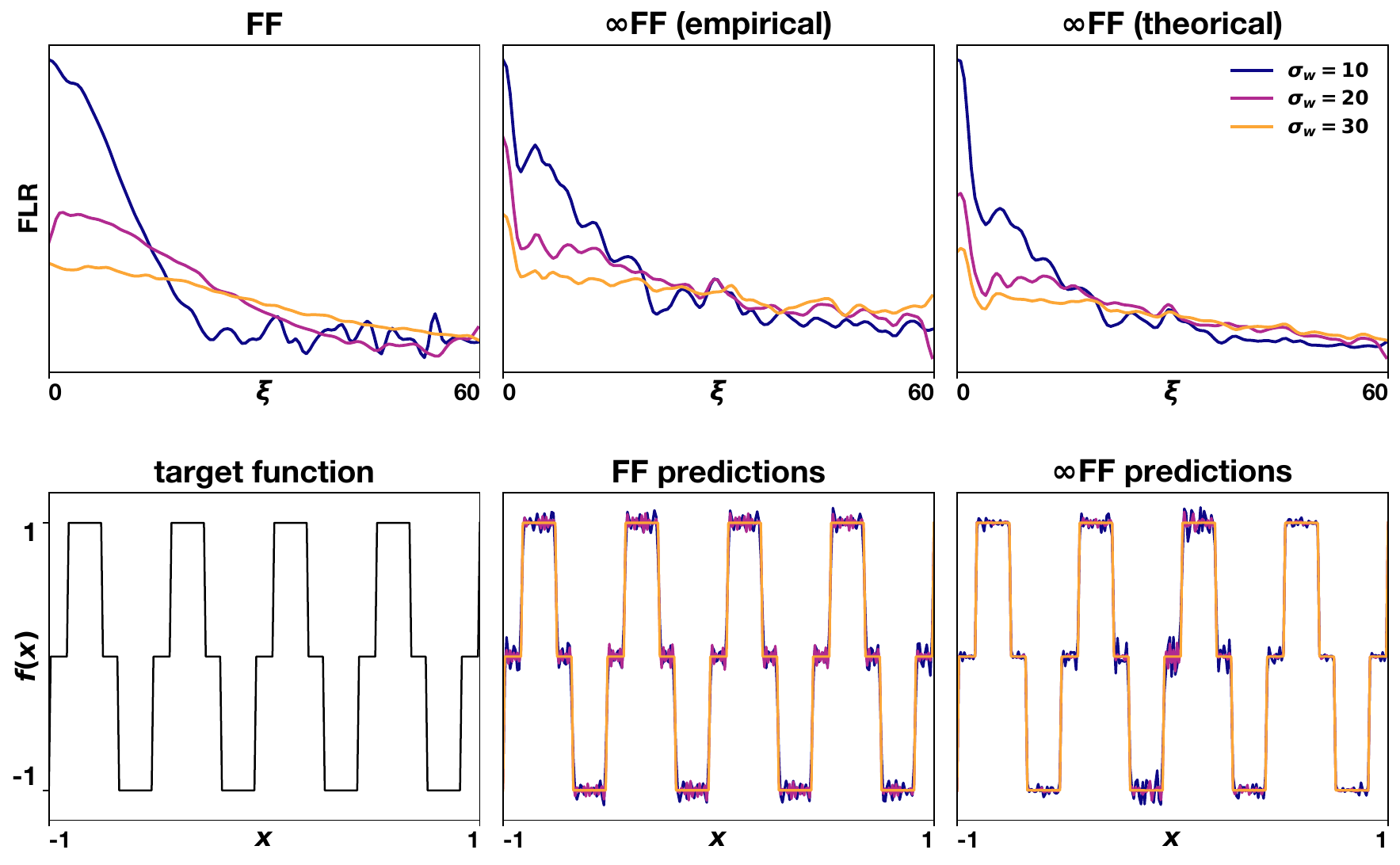}
    %\vspace{-4mm}
    \caption{Comparison of the frequency learning behavior of standard FF and $\infty$FF for the one-dimensional fitting problem $\widetilde f(x)=\mathsf{round}(\sin(4.2\pi x))$. The top row shows, from left to right, the FLR of standard FF, the empirical FLR of $\infty$FF estimated directly from the training dynamics, and the theoretical FLR of $\infty$FF computed from equation~\eqref{eq:FLR_infFF}. The curves correspond to three Gaussian initializations $\rho_{\mathbf w}$ with different standard deviations. For the FLR estimation, a learning rate of $10^{-5}$ and $1000$ training iterations are used; the reported curves are averaged over $100$ independent initializations and mildly smoothed to reduce fluctuations induced by initialization randomness. Since the three FLRs are obtained through different procedures and therefore have different absolute scales, each panel is displayed using its own $y$-axis range. The bottom row shows the target function, the predictions obtained with standard FF for the three Gaussian initializations, and the corresponding predictions obtained with $\infty$FF using $r=0.5$. For these reconstruction experiments, the networks are trained for $3000$ iterations with learning rate $0.05$. The empirical and theoretical $\infty$FF learning rates exhibit similar frequency-dependent structures, supporting the spectral-coupling behavior predicted by \eqref{eq:FLR_infFF}, while the bottom row illustrates how these differences in frequency learning translate into the final fitted signals.}
    \label{fig:FLR}
    %\vspace{-3mm}
\end{figure*}

Based on this expression, \citet{molina2026optimizing} defined the \emph{Frequency Learning Rate} (FLR), denoted by $\kappa$, through the short-time expansion
\begin{equation}
    \log\left|\widehat r_{\theta_t}(\boldsymbol{\xi})\right|
    =
    \log\left|\widehat r_{\theta_0}(\boldsymbol{\xi})\right|
    -
    \kappa(\boldsymbol{\xi})t
    +o(t),
    \qquad t\rightarrow0.
\end{equation}
For the standard FF architecture, this gives
\begin{equation}
    \kappa_{\rm FF}(\boldsymbol{\xi})
    =
    \rho_{\mathbf w}(\boldsymbol{\xi}).
    \label{eq:FLR_FF_appendix}
\end{equation}

We can analogously define an FLR for $\infty$FF. For any frequency satisfying $\widehat r_{\theta_0}(\boldsymbol{\xi})\neq0$, differentiating $\log|\widehat r_{\theta_t}(\boldsymbol{\xi})|$ at $t=0$ gives
\begin{equation}
    \left.\frac{d}{dt}\log\left|\widehat r_{\theta_t}(\boldsymbol{\xi})\right|\right|_{t=0} = \operatorname{Re}\left[\frac{\partial_t\widehat r_{\theta_t}(\boldsymbol{\xi})|_{t=0}}{\widehat r_{\theta_0}(\boldsymbol{\xi})}\right].
\end{equation}
Hence, the corresponding initial FLR is
\begin{equation}
    \kappa_{\rm \infty}(\boldsymbol{\xi})= \operatorname{Re}\left[\sum_{m,n=1}^{\infty} \frac{c_m c_n}{n^d} \rho_{\mathbf w}\left(\frac{\boldsymbol{\xi}}{n}\right)\frac{\widehat r_{\theta_0} \left(\frac{m}{n}\boldsymbol{\xi}\right)}{\widehat r_{\theta_0}(\boldsymbol{\xi})}\right].\label{eq:FLR_infFF}
\end{equation}
If the relevant Fourier coefficients have the same phase, the quantity inside the brackets is real, and the real-part operator can be omitted.

Equation~\eqref{eq:FLR_infFF} highlights a fundamental difference with the standard FF learning rate in \eqref{eq:FLR_FF_appendix}. For classical FF, the FLR at frequency $\boldsymbol{\xi}$ depends only on the initialization density $\rho_{\mathbf w}(\boldsymbol{\xi})$. For $\infty$FF, in contrast, the FLR depends on three ingredients: the initialization density through $\rho_{\mathbf w}(\boldsymbol{\xi}/n)$, the harmonic coefficients $c_m c_n$, and the spectral content of the initial residual through
\begin{equation}
    \frac{\widehat r_{\theta_0}((m/n)\boldsymbol{\xi})}{\widehat r_{\theta_0}(\boldsymbol{\xi})}.
\end{equation}
Thus, the learning rate at a given frequency can be enhanced or reduced by residual components located at other, rescaled frequencies.
\begin{figure*}[ht]
    \centering
    \includegraphics[width=.9\textwidth]{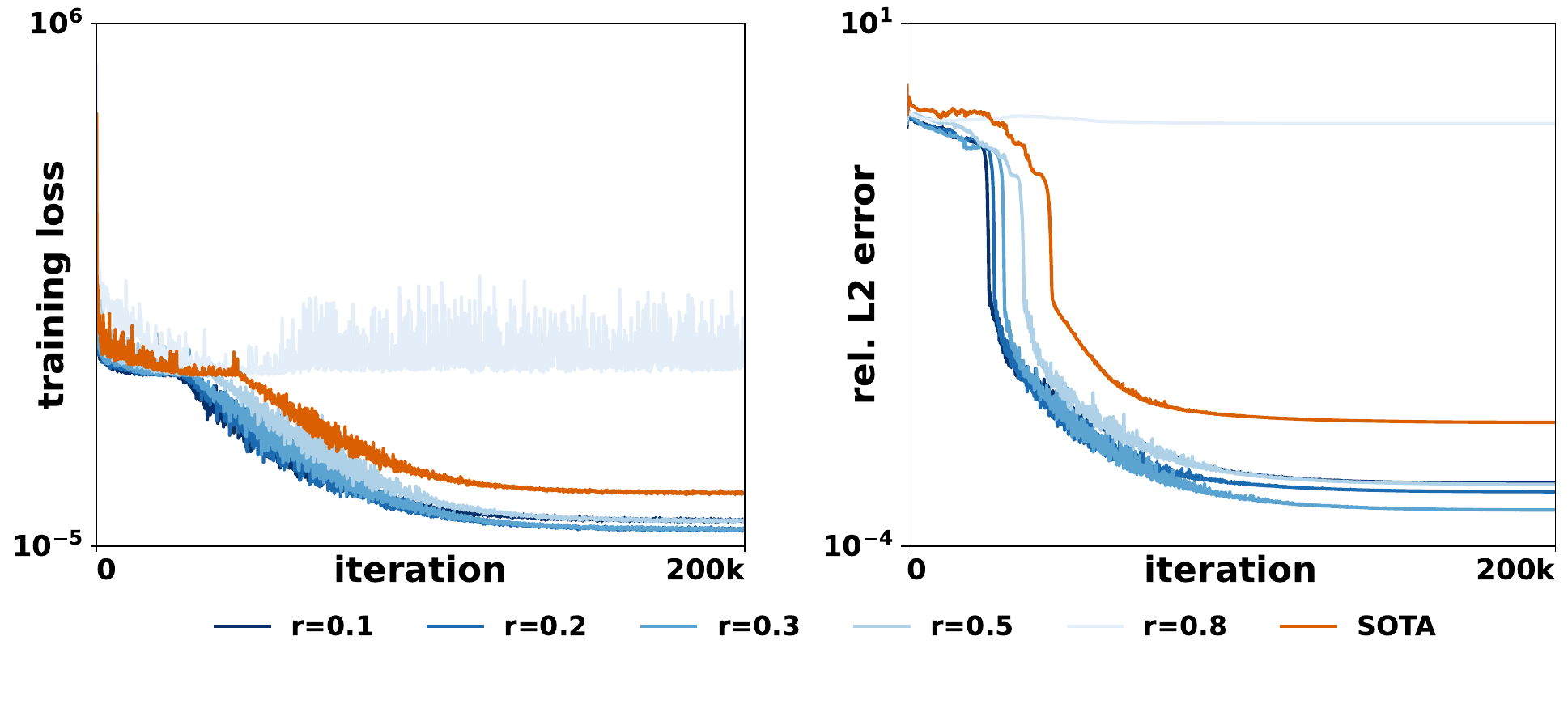}
    %\vspace{-5mm}
    \caption{Effect of the parameter $r$ on the training dynamics for the advection equation, with all other hyperparameters fixed to their SOTA configuration. The left panel shows the training loss, while the right panel shows the relative $L^2$ error. The blue curves correspond to different values of the parameter $r$ in the $\infty$FF model, namely $r\in\{0.1,0.2,0.3,0.5,0.8\}$, with darker blue indicating smaller values of $r$. The orange curve corresponds to the standard Modified FF baseline. The figure shows that the training dynamics can vary significantly as $r$ changes; however, nearby values of $r$ exhibit qualitatively similar behavior.}
    \label{fig:r_behaviour}
\end{figure*}

As a simple illustration, consider a truncation to the first two harmonics, so that $m,n\in\{1,2\}$. Equation~\eqref{eq:infFF_frozen_appendix} then becomes
\begin{align}
    \frac{\partial\widehat r_{\theta_t}}{\partial t}
    = &-c_1^2\rho_{\mathbf w}(\boldsymbol{\xi})\widehat{r}_{\theta_t}(\boldsymbol{\xi}) - \frac{c_2^2}{2^d}\rho_{\mathbf w}\left(\frac{\boldsymbol{\xi}}{2}\right)\widehat r_{\theta_t}(\boldsymbol{\xi}) \\
    & -c_1c_2 \rho_{\mathbf w}(\boldsymbol{\xi})\widehat r_{\theta_t}(2\boldsymbol{\xi}) - \frac{c_1c_2}{2^d}\rho_{\mathbf w} \left(\frac{\boldsymbol{\xi}}{2}\right)\widehat r_{\theta_t}\left(\frac{\boldsymbol{\xi}}{2}\right). \nonumber
\end{align}
Its corresponding FLR is therefore
\begin{align}
    \kappa_{\rm \infty}=&
    \operatorname{Re}\Bigg[c_1^2\rho_{\mathbf w}(\boldsymbol{\xi})+\frac{c_2^2}{2^d}\rho_{\mathbf w}\left(\frac{\boldsymbol{\xi}}{2}\right) \label{eq:two_harmonics_FLR}\\
    &+c_1c_2\rho_{\mathbf w}(\boldsymbol{\xi})\frac{\widehat r_{\theta_0}(2\boldsymbol{\xi})}{\widehat r_{\theta_0}(\boldsymbol{\xi})}+\frac{c_1c_2}{2^d}\rho_{\mathbf w}\left(\frac{\boldsymbol{\xi}}{2}\right)\frac{\widehat r_{\theta_0}(\boldsymbol{\xi}/2)}{\widehat r_{\theta_0}(\boldsymbol{\xi})}\Bigg].\nonumber
\end{align}
Even this two-harmonic example already illustrates the main distinction from standard FF: the learning of frequency $\boldsymbol{\xi}$ is influenced not only by the initialization density associated with that frequency, but also by residual components at the higher frequency $2\boldsymbol{\xi}$ and the lower frequency $\boldsymbol{\xi}/2$. This spectral coupling is absent in the standard FF architecture and constitutes one of the main mechanisms through which $\infty$FF modifies the frequency-learning dynamics.

To illustrate this behavior numerically, we compute $\kappa_{\rm FF}$ and $\kappa_{\rm \infty}$ for a one-dimensional fitting task with target function
\begin{equation}
    \widetilde f(x)= \mathsf{round}\!\left(\sin(4.2\pi x)\right),
\end{equation}
where $\mathsf{round}(\cdot)$ denotes rounding to the nearest integer. Figure~\ref{fig:FLR} compares the resulting FLRs for three Gaussian initializations of the first-layer frequencies. In all three cases, $\infty$FF exhibits, in general, larger FLRs than the corresponding standard FF architecture over the relevant frequency range. Moreover, whereas $\kappa_{\rm FF}$ directly follows the shape of the initialization density $\rho_{\mathbf w}$, the shape of $\kappa_{\rm \infty}$ is modified by the spectral interactions appearing in \eqref{eq:FLR_infFF}. This provides a direct illustration of the frequency-coupling mechanism induced by the higher harmonics of $\infty$FF.

\begin{figure}[ht]
    \centering
    \includegraphics[width=\linewidth]{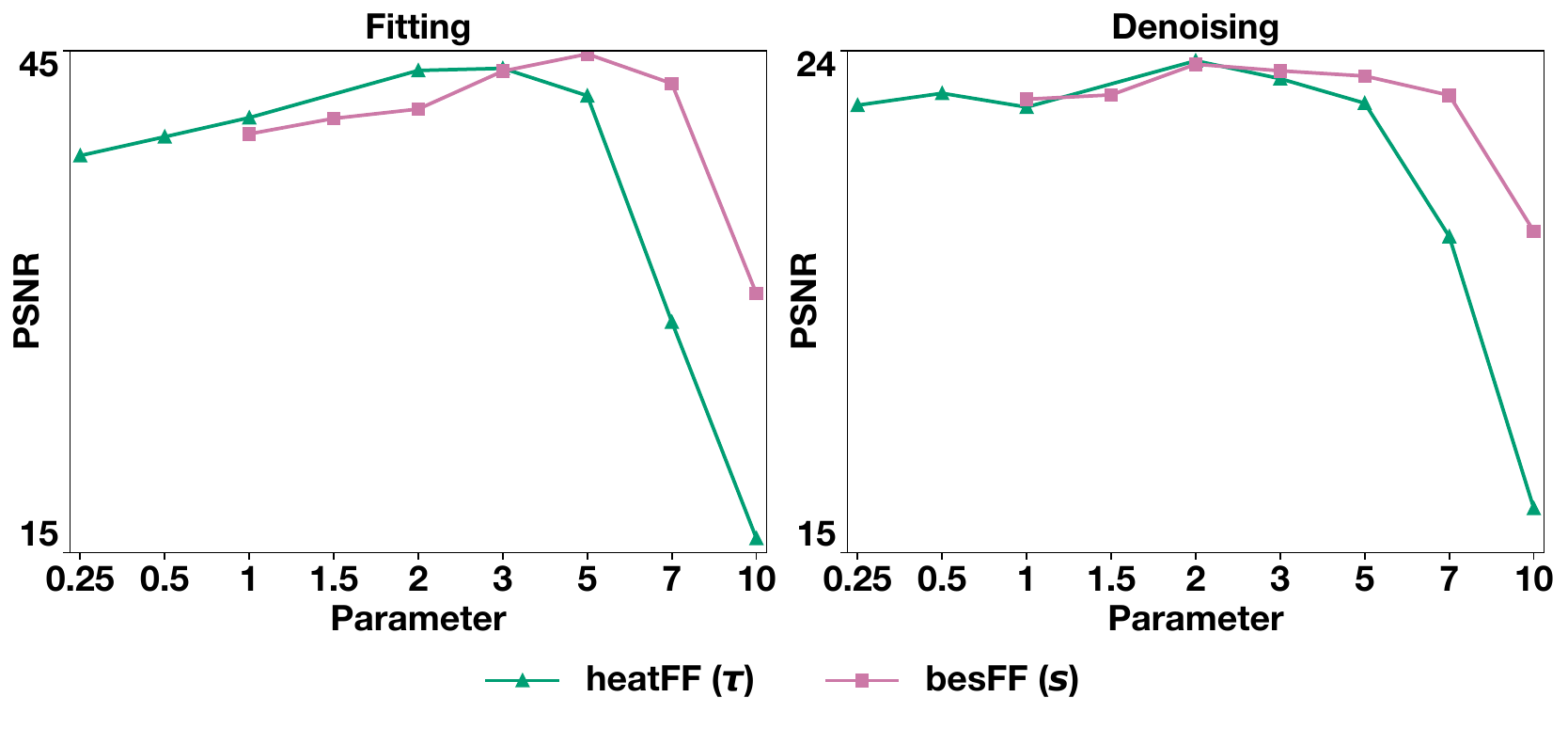}
    \caption{Ablation study of the Infinite FF parameters for the Bessel and heat variants. We perform a grid search over the parameters $s$ and $\tau$ and report the resulting PSNR. The left and right panels correspond to the image fitting and denoising tasks, respectively.}
    \label{fig:activation_ablation}
\end{figure}

\begin{figure}[ht]
    \centering
    \includegraphics[width=\linewidth]{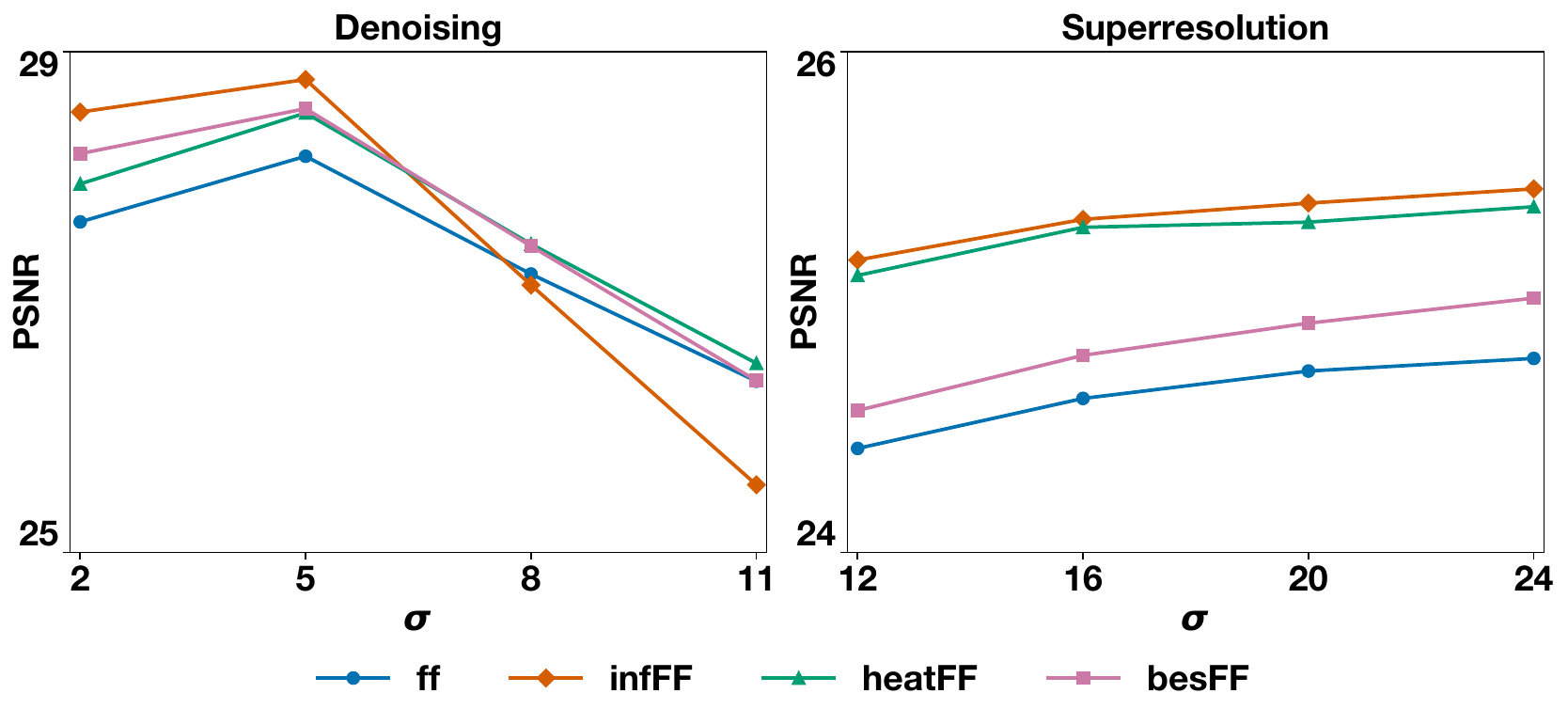}
    \caption{Ablation study of the initialization scale $\sigma$, corresponding to the standard deviation of the Gaussian initialization of the first-layer frequencies. PSNR is reported for FF, infFF, Bessel FF, and heat FF on denoising (left) and super-resolution (right). All models exhibit similar trends with respect to $\sigma$, supporting the use of the same default initialization scale across the different FF variants. Based on these experiments, we use $\sigma=5$ for denoising and $\sigma=25$ for super-resolution and image fitting; the latter exhibits a similar dependence on $\sigma$ to super-resolution.}
    \label{fig:sigma_ablation}
\end{figure}

\section{Hyperparameter selection}\label{app:Hyperparameter_selection}

This section provides additional qualitative and optimization results supporting the use of $\infty$FF as a drop-in replacement for standard Fourier-feature embeddings. We complement the quantitative comparisons in the main text with representative predictions, reconstruction errors, and training dynamics from the PINN and MRI experiments. In particular, we illustrate the predicted PDE solutions, the sensitivity of the optimization dynamics to the parameter $r$, and the convergence behavior of the proposed replacement under otherwise unchanged SOTA configurations. We also report representative MRI reconstructions for eight patients, providing further qualitative evidence that the benefits of $\infty$FF extend beyond the controlled benchmark problems considered in the main experiments.

\begin{figure*}[ht]
    \centering
    \includegraphics[width=\textwidth]{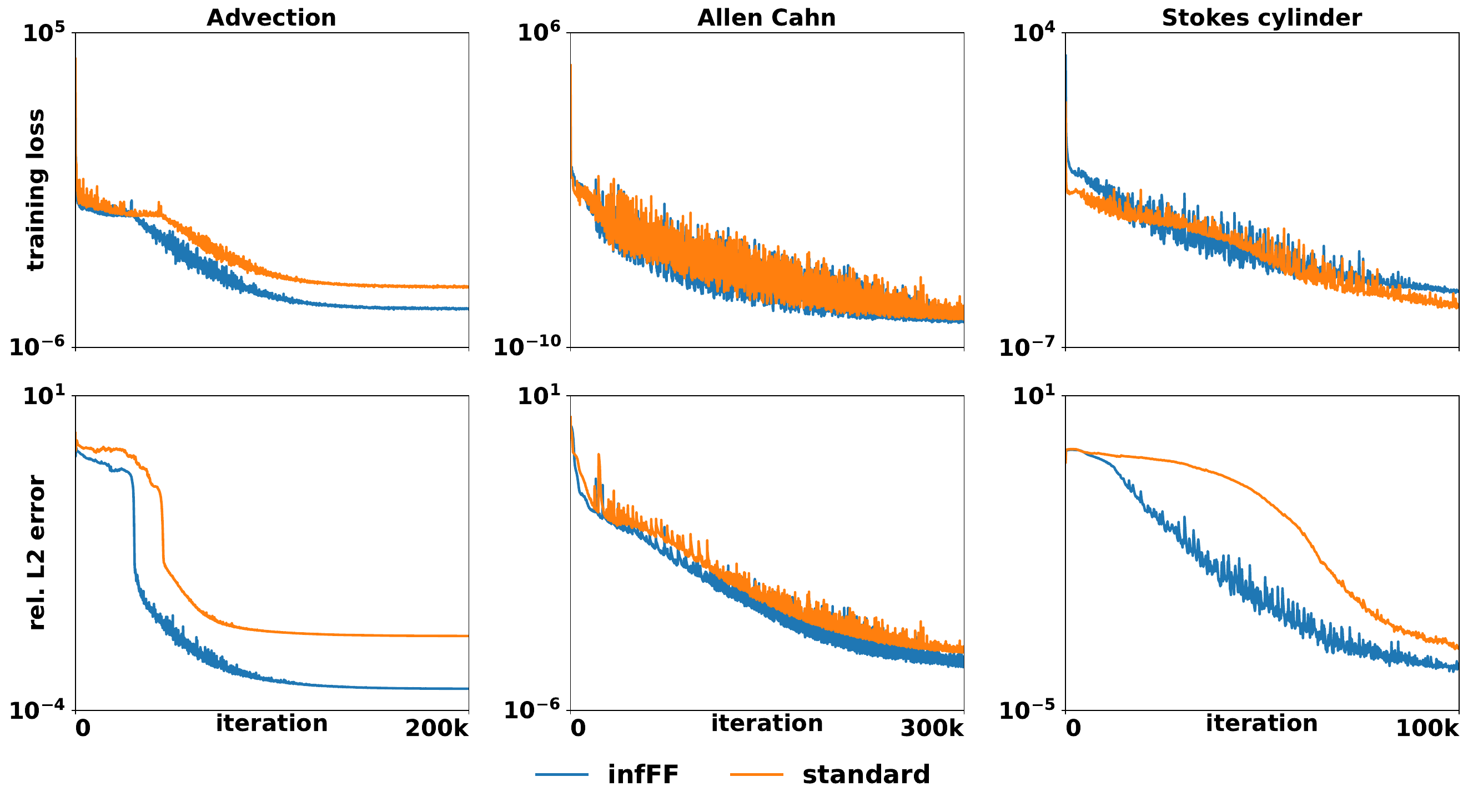}
    %\vspace{-8mm}
    \caption{Representative PINN training dynamics using the original modified FF network and its Poisson $\infty$FF replacement. The Poisson variant achieves higher accuracy and reaches comparable error levels in fewer iterations.}
    \label{fig:lossesjaxpi}
\end{figure*}

\section{Complementary results of $\infty$FF as a Drop-in Replacement}\label{app:JAXPI-MRI}

\begin{figure*}[ht]
    \centering
    \includegraphics[width=0.9\textwidth]{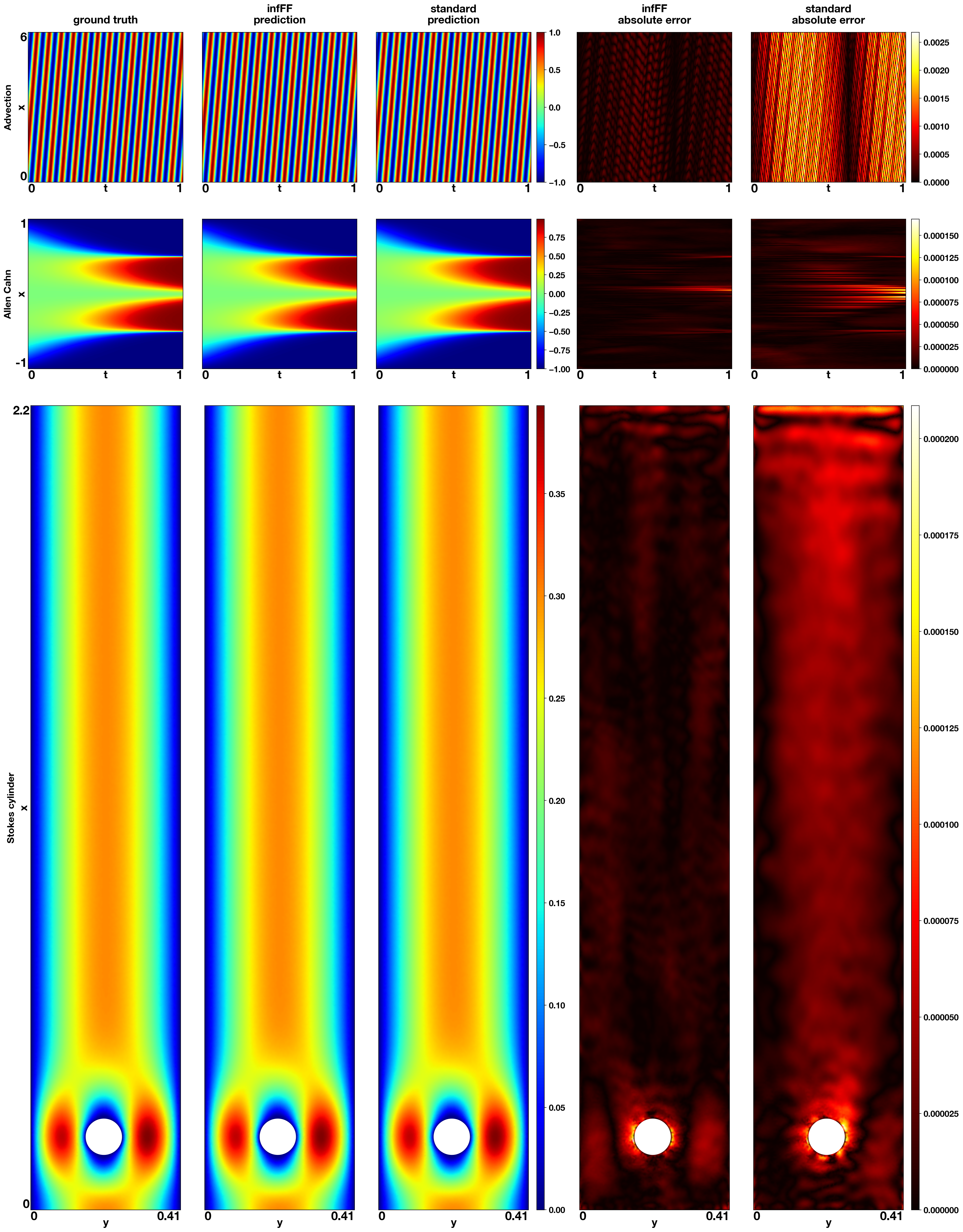}
    \caption{Qualitative comparison of the reconstructed solutions obtained with the modified FF and the $\infty$FF with SOTA configuration. Each row corresponds to one benchmark equation (advection, Allen–Cahn, and Stokes-cylinder). The columns show the ground-truth solution, the prediction obtained with the $\infty$FF network, the prediction obtained with the modified FF, the absolute error of the $\infty$FF, and the absolute error of the modified FF. The predictions produced by both methods closely match the ground truth, while the proposed drop-in replacement generally yields lower reconstruction errors, particularly for the advection equation.}
    \label{fig:jaxpi}
\end{figure*}

\begin{figure*}[ht]
    \centering
    \includegraphics[width=0.82\textwidth]{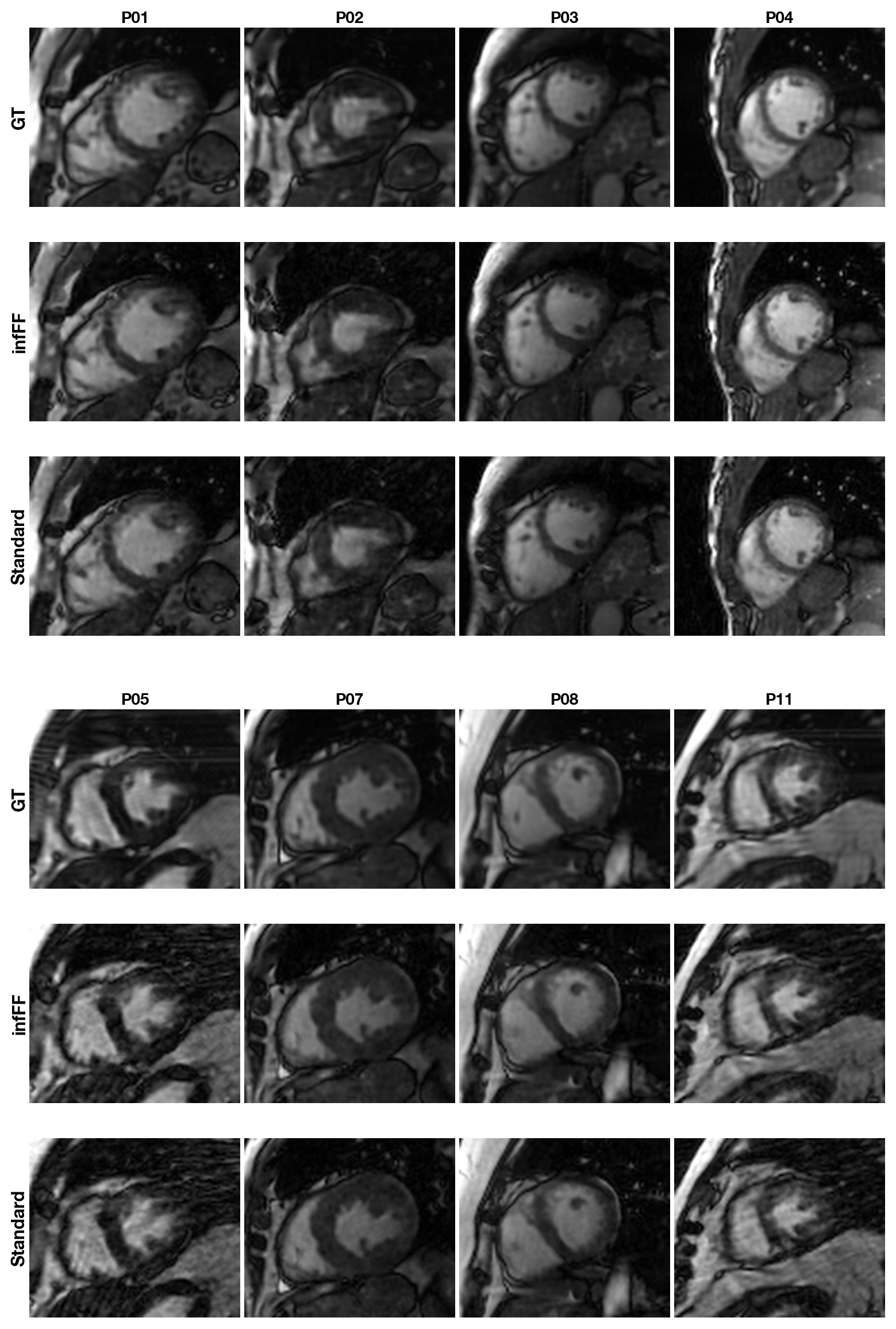}
    \caption{Qualitative comparison of 2D cardiac cine MRI reconstructions at \(26\times\) acceleration, using 8 of 196 spokes per frame. The \(6\times4\) panel shows eight patients: rows 1--3 correspond to the first four patients and rows 4--6 to the remaining four. Within each patient group, the rows show the ground truth (GT), the proposed infFF reconstruction, and the baseline reconstruction, respectively.}
    \label{fig:MRIpredictions}
\end{figure*}

\end{document}